%% file: main.tex
\documentclass[10pt,twocolumn,letterpaper]{article}
\usepackage[pagenumbers]{paperstyle}
\input{preamble}

\definecolor{linkblue}{rgb}{0.21,0.49,0.74}
\usepackage[breaklinks,colorlinks,allcolors=linkblue]{hyperref}

\title{\methodname: Segmenting Every Instance in Pathology Images by Learning Where to Click}
\author{
Runxuan Tang\textsuperscript{1} \quad
Ruiyang Yan\textsuperscript{2} \quad
Zeyu Liu\textsuperscript{1,3} \quad
Tianyi Zhang\textsuperscript{1} \quad
Xiangyu Zhao\textsuperscript{4}\\[4pt]
{\normalsize \textsuperscript{1}National University of Singapore \quad
\textsuperscript{2}Sun Yat-sen University}\\
{\normalsize \textsuperscript{3}PuzzleLogic Pte. Ltd., Singapore \quad
\textsuperscript{4}Monash University}
}

\begin{document}
\maketitle
\input{sec/0_abstract}
\input{sec/1_intro}
\input{sec/2_related_work}
\input{sec/3_method}
\input{sec/4_experiments}
\input{sec/5_conclusion}
{
    \small
    \bibliographystyle{ieeenat_fullname}
    \bibliography{main}
}
\end{document}

%% file: preamble.tex
\usepackage{graphicx}
\usepackage{amsmath}
\usepackage{amssymb}
\usepackage{booktabs}
\usepackage{multirow}
\usepackage{xcolor}
\usepackage{colortbl}
\definecolor{oursbg}{RGB}{225,238,251}
\definecolor{headbg}{RGB}{238,238,238}
\newcommand{\ours}{\rowcolor{oursbg}}
\newcommand{\hdr}{\rowcolor{headbg}}
\usepackage{xspace}
\usepackage{pifont}
\usepackage{algorithm}
\usepackage[noend]{algpseudocode}
\newcommand{\methodname}{PathClick\xspace}
\newcommand{\act}[1]{\texttt{#1}}
\newcommand{\cmark}{\textcolor{green!50!black}{\ding{51}}}
\newcommand{\xmark}{\textcolor{red!70!black}{\ding{55}}}
\newcommand{\pmark}{\textcolor{orange!80!black}{$\circ$}}

\usepackage{placeins}
\usepackage{enumitem}
\usepackage{tikz}

%% file: sec/0_abstract.tex
\begin{abstract}
Instance segmentation underlies the measurement of cells in pathology images, and users increasingly want to say in plain language which objects to segment.
Current models cannot do both at once: language-driven segmenters return one or a few masks, or every instance of one fixed noun, while instance segmenters ignore the request altogether.
We present \methodname, which treats segmentation from language as the gradual construction and correction of an \emph{instance set}.
A vision-language model (VLM) reads the request, inspects the instances drawn on the image so far, and calls a frozen promptable segmenter to add missing instances, repair or delete wrong ones, and decide when to stop.
Three components make this process learnable: coverage-first expert trajectories that give consistent action labels, coverage-aware policy improvement on the agent's own rollouts, and error-typed verification, which checks every instance on a local crop.
On three nucleus segmentation benchmarks, with requests phrased as a user would phrase them, \methodname is the most accurate language-driven method, and it improves the output of segmenters it never saw during training.
It also transfers to unseen tissues, stains, organs, cell types and request wordings.
\end{abstract}

%% file: sec/1_intro.tex
\section{Introduction}
\label{sec:intro}

\begin{figure}[t]
\centering
\includegraphics[width=\linewidth]{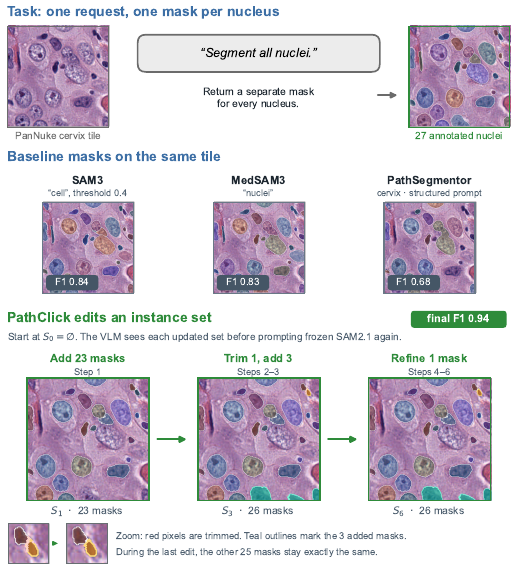}
\caption{\textbf{Instance segmentation as set editing.} On this selected PanNuke cervix test tile, \methodname builds a set of 23 masks from an empty set, then observes it, trims a mask and adds three more. Later clicks refine one mask while the other 25 stay fixed. \methodname reaches .94 object F1. SAM3 uses ``cell'' at threshold 0.4, MedSAM3 uses ``nuclei'', and PathSegmentor uses ``nuclei-level nuclei in cervix pathology''.}
\label{fig:teaser}
\end{figure}

Instance segmentation gives every object in an image its own mask, the basis for counting and measuring objects.
Recent models let users choose these objects with language: reasoning segmentation maps a sentence to a mask~\cite{lai2024lisa,rasheed2024glamm}, and concept segmentation such as SAM3~\cite{carion2025sam3} returns every instance of a short noun phrase.
Most of this progress concerns scenes with a few salient objects.
In digital pathology, where stained tissue is scanned at high resolution, a single $256\times256$ tile can hold tens to hundreds of cell \emph{nuclei}, the small, darkly stained structures whose size, shape and arrangement pathologists use to grade tumours~\cite{elston1991grading} and to judge the immune response~\cite{salgado2015tils}.
Nuclei are tiny, densely packed and often touch, and they change appearance across organs, diseases and stains.
A user may want all of them, or only those of a certain type, size or location, described in their own words; turning such requests into a complete and accurate set of instances is the problem we study.

Existing methods solve parts of it.
Dedicated instance segmenters~\cite{graham2019hovernet,schmidt2018stardist,stringer2021cellpose,horst2024cellvit} are accurate on the classes they were trained for but cannot be told what to segment.
Promptable models~\cite{kirillov2023sam,ravi2024sam2,ma2024medsam} turn points or boxes into good masks, yet someone has to place the prompts.
Concept segmentation models~\cite{carion2025sam3,liu2025medsam3,chen2025pathsegmentor,zhao2025biomedparse} use model-specific prompts. SAM3 is sensitive to the noun (``cell'' works better than ``nuclei'' in our experiments), and PathSegmentor uses a structured prompt specifying the scale, target and tissue.
Reasoning segmentation models built on VLMs~\cite{lai2024lisa,rasheed2024glamm,ren2024pixellm} and segmentation agents~\cite{zhu2025segagent,ibisagent2026} understand richer language but predict or refine one mask, or a few, at a time, so a request covering a hundred touching objects collapses into a single region.
How to turn a request in the user's own words into a set of instances that is accurate, complete and able to correct itself therefore remains open.

Human annotators solve this incrementally: they look at what is already segmented, add the missing objects, fix the wrong masks, and stop when every target is covered.
Following this idea, we treat segmentation from language as the gradual construction and correction of an \emph{instance set}, the masks produced so far: a VLM inspects them and chooses the next operation, and a frozen promptable segmenter turns it into pixels.

We present \methodname, a VLM agent that edits the instance set with a few text actions, adding, refining and deleting instances or terminating, executed by a frozen SAM2.1~\cite{ravi2024sam2}.
Making it work raises three challenges, each answered by one component.
\emph{(a) Consistent action labels.} In a dense tile many next actions are reasonable, and an expert that picks among them by cues the image does not reveal gives similar observations different labels; \emph{coverage-first} expert trajectories follow one order that is predictable from the image.
\emph{(b) Complete coverage.} An agent trained only on expert states misses objects and stops early on its own imperfect results; \emph{coverage-aware policy improvement} relabels the agent's rollouts with a value computed over the whole set, which rewards newly covered objects and penalizes spurious ones.
\emph{(c) Finding wrong instances.} A missing object leaves visible uncovered tissue, but a false or fragmented mask looks like any other outline at tile scale; \emph{error-typed verification} labels each instance on a local crop before editing.
Acting on an instance set, \methodname can also start from another segmenter's output and correct it.

Our contributions are:
\begin{itemize}[leftmargin=*,topsep=2pt,itemsep=1pt,parsep=0pt]
\item \textbf{Segmentation as editing an instance set}. We cast segmentation from a text request as building and correcting a set of instances, decoupling visual reasoning by a VLM from pixel prediction by a frozen promptable segmenter.
\item \textbf{A learnable agent for dense instances}: coverage-first trajectory synthesis, coverage-aware policy improvement, and error-typed verification.
\item \textbf{Evidence on six nucleus datasets.} Given the same request, \methodname outperforms concept segmenters, VLM baselines and an agent that refines a single mask, corrects segmenters it never saw, and transfers to unseen tissues, stains, organs, cell types and wordings.
\end{itemize}

%% file: sec/2_related_work.tex
\section{Related Work}
\label{sec:related}

\paragraph{Pathology image segmentation.}
Tissue segmentation builds on encoder-decoder networks~\cite{ronneberger2015unet} and detect-then-segment frameworks~\cite{he2017maskrcnn}, driven by benchmarks for glands, the tube-like structures lined by cells (GlaS~\cite{sirinukunwattana2017glas}, CRAG~\cite{graham2019mild}), and for nuclei (MoNuSeg~\cite{kumar2017monuseg}, PanNuke~\cite{gamper2019pannuke}, Lizard~\cite{graham2021lizard}).
Pathology foundation models learn general representations~\cite{chen2024uni}, align them with text~\cite{huang2023plip,ikezogwo2023quilt,lu2024conch} and power assistants~\cite{lu2024pathchat}, but they classify, retrieve and describe rather than output instances, while segmentation networks are trained for fixed classes. In \methodname, a VLM interprets the request and a segmentation model produces the pixels.

\paragraph{Foundation models and agents for segmentation.}
Promptable segmenters turn points or boxes into high-quality masks~\cite{kirillov2023sam,ravi2024sam2,ma2024medsam}, and PathoSAM~\cite{griebel2025pathosam} adapts them to nuclei; used without prompts, they fragment or miss dense nuclei~\cite{deng2023samwsi}.
Open-vocabulary detectors~\cite{liu2024groundingdino} and universal segmenters~\cite{zou2023seem} ground text in natural images, and concept segmentation models extend promptable segmentation to text: SAM3~\cite{carion2025sam3} returns every instance of a noun phrase, MedSAM3~\cite{liu2025medsam3} transfers it to medical images, and BiomedParse~\cite{zhao2025biomedparse} and PathSegmentor~\cite{chen2025pathsegmentor} cover biomedical and pathology concepts.
Language models also act through tools~\cite{yao2023react,schick2023toolformer,gupta2023visprog,suris2023vipergpt}, and instruction-tuned VLMs~\cite{liu2023llava} increasingly serve as agents~\cite{yang2025magma}.
For segmentation, reasoning models decode one or a few masks from special tokens~\cite{lai2024lisa,rasheed2024glamm,ren2024pixellm}, while agents operate an interactive segmenter~\cite{sofiiuk2022ritm,liu2023simpleclick,koohbanani2020nuclick}: SegAgent~\cite{zhu2025segagent} imitates simulated annotator clicks and refines its policy by relabelling its own rollouts, and IBISAgent~\cite{ibisagent2026} brings click-based refinement to biomedical images with reinforcement learning~\cite{shao2024deepseekmath}.
In both agents, the state is one target mask and the reward is its IoU.
\methodname instead acts on a whole instance set and learns, through coverage-first trajectories and coverage-aware policy improvement, to build and correct that set.

\paragraph{Pathology instance segmentation.}
Nuclei are small, numerous and often touch, so instance methods add cues that separate neighbours: contour maps~\cite{chen2016dcan}, star-convex polygons~\cite{schmidt2018stardist}, flow fields~\cite{stringer2021cellpose} and horizontal-vertical distance maps~\cite{graham2019hovernet}, with further gains from pretrained vision backbones~\cite{horst2024cellvit}.
They segment predefined classes and ignore requests. Text-conditioned segmenters return instance sets or semantic masks, and their accuracy depends on the prompt wording~\cite{wu2026promptgroup}. Finding and fixing their own errors requires another step, a form of self-correction~\cite{madaan2023selfrefine} that is hard for language models without external feedback~\cite{huang2024cannot,tyen2024llms}. \methodname finds missing instances by multi-step interaction and corrects wrong ones by error-typed verification, from scratch or starting from another segmenter's output.

\begin{table}[t]
\centering\small
\resizebox{\linewidth}{!}{\begin{tabular}{l ccccc}
\toprule
\hdr & Free-form & Instance & Iterative & Corrects other & Readable \\
\hdr Method & request & output & correction & models' output & reasoning \\
\midrule
SAM2 automatic masks~\cite{ravi2024sam2} & \xmark & \cmark & \xmark & \xmark & \xmark \\
SAM3~\cite{carion2025sam3}, MedSAM3~\cite{liu2025medsam3} & \pmark & \cmark & \xmark & \xmark & \xmark \\
PathSegmentor~\cite{chen2025pathsegmentor} & \pmark & \xmark & \xmark & \xmark & \xmark \\
LISA~\cite{lai2024lisa} & \cmark & \xmark & \xmark & \xmark & \pmark \\
Single-mask click agent~\cite{ibisagent2026} & \cmark & \xmark & \cmark & \xmark & \cmark \\
\ours \methodname (ours) & \cmark & \cmark & \cmark & \cmark & \cmark \\
\bottomrule
\end{tabular}}
\caption{\textbf{Capabilities.} \methodname is the only approach with all five. \pmark{} denotes restricted text prompts or partial reasoning.}
\label{tab:caps}
\end{table}

%% file: sec/3_method.tex
\section{Method}
\label{sec:method}

\subsection{Problem Formulation}
\label{sec:formulation}
Given an image $I$ and a natural-language request $q$, language-driven instance segmentation predicts the set of instance masks $\mathcal{G}=\{G_j\}_{j=1}^{m}$ that $q$ refers to, where the number of targets $m$ is unknown.
In a dense image, a one-shot prediction cannot look at its own result to see which targets are still uncovered or which masks need repair, so we formulate the task as a sequential decision process.
The state is an explicit instance set $\mathcal{S}_t=\{(P_i,M_i)\}_{i=1}^{n_t}$, where $P_i$ are the visual prompts of instance $i$ (a box and positive or negative points) and $M_i=\mathcal{T}(I,P_i)$ is its mask from a frozen promptable segmenter $\mathcal{T}$; masks are kept disjoint.
Unlike a single foreground mask, this lets one instance be added, modified or deleted without re-predicting the image.
The observation $o_t$ is the image with every current instance overlaid and outlined, and the policy chooses the next action from it and the request, $a_t=\pi_\theta(o_t,q)$.
An episode ends when the agent terminates or after $T_{\max}$ steps and returns the masks in $\mathcal{S}_T$; the goal is to maximize their agreement with $\mathcal{G}$ under instance-level metrics.

\subsection{Framework Overview}
\label{sec:overview}

\begin{figure*}[t]
\centering
\includegraphics[width=\linewidth]{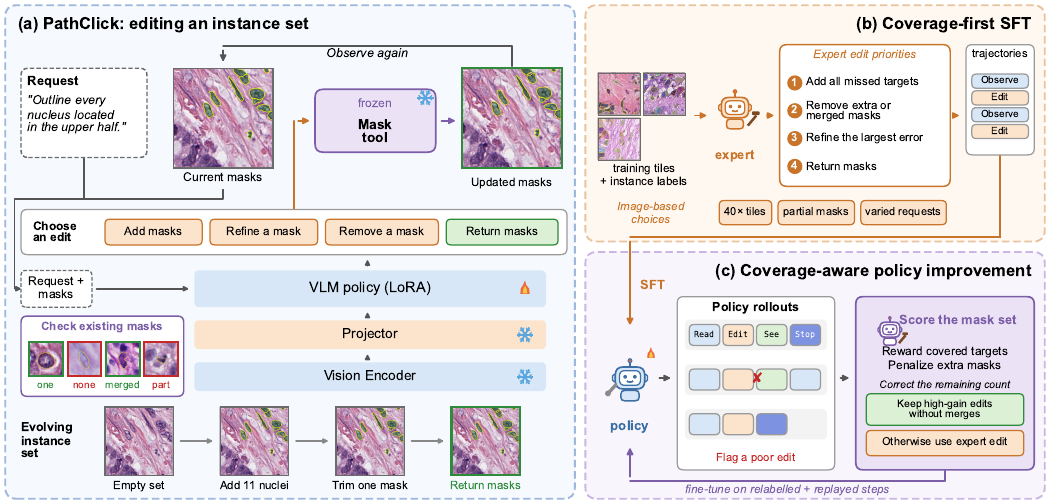}
\caption{\textbf{Overview of \methodname.} (a) The VLM reads the request and current masks, chooses an edit, and observes the updated set. A frozen promptable segmenter produces masks. When given masks from another model, the VLM checks local crops and removes false or partial nuclei (red). This PanNuke rollout targets a subset of nuclei. The quantitative evaluation uses requests for all nuclei. (b) A coverage-first expert provides imitation trajectories. (c) The policy scores edits by their effect on the instance set and uses expert labels for edits with low coverage gains or merges.}
\label{fig:overview}
\end{figure*}

\begin{table}[t]
\centering\small
\resizebox{\linewidth}{!}{\begin{tabular}{ll}
\toprule
\hdr Action & Effect on the instance set \\
\midrule
\act{New Instances [$b_1,\dots,b_k$]} & add one instance per box ($k\le48$) \\
\act{Positive Point (x,y)} & extend the nearest instance \\
\act{Negative Point (x,y)} & cut the instance containing $(x,y)$ \\
\act{Remove Instances [$p_1,\dots,p_k$]} & delete the instance at each point \\
\act{Terminate} & return the instance set \\
\bottomrule
\end{tabular}}
\caption{\textbf{Action space.} Actions are plain text with integer coordinates in $[0,1000)$; the frozen segmenter produces all pixels.}
\label{tab:actions}
\end{table}

\methodname pairs a VLM, Qwen3-VL-8B~\cite{qwen3vl2025}, with a frozen promptable segmenter, SAM2.1~\cite{ravi2024sam2} (\cref{fig:overview}), so that the VLM contributes language understanding and visual reasoning and the segmenter contributes accurate masks.
At every step the VLM looks at the current outlines, names the targets that are still missing or inaccurate, estimates how many remain, and emits one action from \cref{tab:actions}.
\act{New Instances} covers many missing targets at once, positive and negative points refine a boundary, \act{Remove Instances} deletes wrong instances, and \act{Terminate} ends the episode.
The VLM never generates pixels; it only decides where and how to act, which keeps its native text output space and makes every decision readable.
Three mechanisms make this learnable: coverage-first trajectories give consistent labels (\cref{sec:traj}), coverage-aware policy improvement teaches the agent to recover from its own states (\cref{sec:value}), and error-typed verification finds wrong instances that are hard to see in the full view (\cref{sec:verify}).

\subsection{Coverage-First Trajectory Synthesis}
\label{sec:traj}
Unlike single-object interactive segmentation, a dense tile admits many reasonable next actions.
If an expert chooses among them by object size or by the prompt the segmenter happens to prefer, visually similar observations receive different labels, and the policy cannot learn.
Our expert therefore follows an order that is predictable from the image.

\paragraph{Coverage-first expert.}
The expert (\cref{alg:expert}) compares $\mathcal{S}$ with $\mathcal{G}$, labels each target as \emph{missed}, \emph{unfinished} or done, and flags predicted instances that are \emph{spurious} (overlapping no target) or \emph{merged} (covering several targets).
Coverage comes first: it creates instances for missed targets, then deletes spurious and merged instances whose removal and re-covering raises the coverage value of \cref{sec:value}, then refines unfinished instances with points, and terminates when nothing is left.
Each step becomes a training sample whose reasoning states the error type, its location and the number of remaining targets.

\begin{algorithm}[t]
\caption{Coverage-first expert (one step)}
\label{alg:expert}
\begin{algorithmic}[1]
\Require image $I$, targets $\mathcal{G}$, instance set $\mathcal{S}$, segmenter $\mathcal{T}$, capacity $K$
\State $\mathcal{M}\gets$ targets with best IoU $<0.1$ and coverage $<0.5$
\If{$\mathcal{M}\neq\emptyset$}
  \State $B\gets$ boxes of $\mathcal{M}$ in reading order, first $K$
  \State drop $b\in B$ whose mask $\mathcal{T}(I,b)$ covers $\ge2$ targets
  \State \Return \act{New Instances}$(B)$
\EndIf
\State $\mathcal{W}\gets$ spurious or merged instances of $\mathcal{S}$ whose removal and re-covering raises $Q$
\If{$\mathcal{W}\neq\emptyset$} \Return \act{Remove Instances}(interiors of $\mathcal{W}$ in reading order) \EndIf
\State $i^\star\gets$ unfinished instance with largest error region $E$
\If{$i^\star$ exists} \Return \act{Positive/Negative Point}(interior of $E$) \EndIf
\State \Return \act{Terminate}
\end{algorithmic}
\end{algorithm}

\paragraph{Predictable coverage order.}
Missed targets are listed in reading order (left to right, top to bottom), not by size or prompt preference, and always prompted with boxes, which on the training data localize pathology objects far more reliably than single points.
The expert adds at most $K$ instances per step, matching the segmenter's capacity, so no target is silently dropped.

\paragraph{Consistent scale and partially covered states.}
All nucleus images are processed as tiles of about $256\times256$ pixels at $40\times$ magnification (the standard scanner resolution, about $0.25\,\mu$m per pixel), in training and at inference.
The expert covers most targets in a few steps and so rarely shows an incomplete result, which the agent's own first action often produces.
We therefore delete a random 20--80\% of the expert's final instances and label each such \emph{partially covered state} with the expert's next action, so the agent learns both to start from an empty set and to complete an existing one.

\paragraph{Instruction diversity.}
Each structure has ten training wordings of the request for all targets, so the agent does not tie its behaviour to one string; test wordings never appear in training.

\subsection{Coverage-Aware Policy Improvement}
\label{sec:value}
Imitation only shows the agent states produced by the expert, whereas at inference it must act on its own imperfect results; this mismatch leads to compounding errors~\cite{ross2011dagger}, which in our setting show up as missed objects and early stopping.
We therefore let the agent learn from the states it produces itself.

\paragraph{Set-level coverage value.}
Interactive segmenters score an action by the IoU of one mask, but in an instance set a good action may also add a target or delete a wrong one, so we score a state with
\begin{equation}
Q(\mathcal{S}) = \frac{\sum_j \max_i \mathrm{IoU}(G_j,M_i)}{|\mathcal{G}| + |\{i:\max_j \mathrm{IoU}(G_j,M_i)<0.1\}|},
\label{eq:q}
\end{equation}
where $G_j$ are ground-truth and $M_i$ predicted instances.
The numerator measures how well each target is matched, and the denominator adds the spurious predictions to the targets, so $Q$ rises when a target is covered or a mask improves and falls when a spurious instance appears.
Since $Q$ alone does not keep neighbouring targets apart, merged instances are checked explicitly.

\paragraph{Relabelling by coverage gain.}
We roll out the imitation policy on training images.
At every visited state the expert proposes an action with gain $\Delta Q^\star$, and the agent's own action achieves $\Delta Q$.
The agent's action is kept as the target if it is valid, creates no merged instance and reaches $\Delta Q\geq\max(\epsilon,\rho\,\Delta Q^\star)$ with $\rho=0.8$; otherwise the expert's action replaces it.
This keeps actions that differ from the expert's but still improve the set.
During rollouts the agent's action is executed whenever it makes progress, so the states reflect its own results; termination is kept only if the expert would also stop, and the remaining-target count in the reasoning is set to its true value, which teaches the agent when it is done.
The relabelled steps join the expert trajectories for fine-tuning.
Unlike prior relabelling~\cite{ross2014aggrevate,zelikman2022star,zhu2025segagent}, this scores the coverage of a whole instance set and handles spurious and merged instances explicitly.

\subsection{Error-Typed Instance Verification}
\label{sec:verify}
\begin{figure}[t]
\centering
\includegraphics[width=\linewidth]{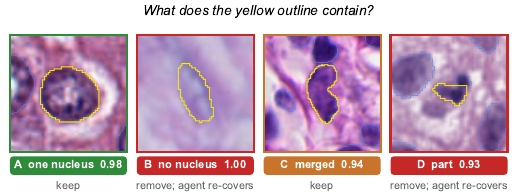}
\caption{\textbf{Error-typed verification} of SAM3 instances on test tiles: the local crop the verifier sees, its answer and its probability. Thresholds chosen on training images remove instances that contain no nucleus or only part of one. Merged instances are kept, because removing one only pays off if every nucleus it hides is covered again.}
\label{fig:verify}
\end{figure}
A missing instance leaves uncovered tissue that is easy to see in the full tile, whereas a false, merged or fragmentary instance can look like any correct outline at that scale, and language models struggle to locate their own errors without targeted feedback~\cite{huang2024cannot,tyen2024llms}.
We therefore separate finding errors from fixing them.
For each instance $M_i$, the same VLM sees a crop about twice the size of the instance, with $M_i$ outlined in bold and its neighbours in thin lines (\cref{fig:verify}), which shows what lies inside the mask and around it.
Since different errors call for different remedies~\cite{bolya2020tide}, it answers one of four types: exactly one object (correct), no object (false), several objects (merged), or part of an object (fragment).
Labels come from the ground truth of training images, applied to a real segmenter's outputs and to simulated proposals with injected errors.
At inference, the probability of each type is read from the logits of the four answer letters, and an instance is removed when the probability of being false or a fragment exceeds a threshold chosen on held-out training images; the agent then covers the freed area with its usual actions.
Merged instances are kept, since removing one helps only if all objects it hides are covered again.
Verification costs one forward pass per instance and applies to any segmenter's output.

\subsection{Training and Inference}
\label{sec:train}
\paragraph{Training.}
We train LoRA adapters of rank 32 on all linear layers of the language model of Qwen3-VL-8B with LLaMA-Factory~\cite{zheng2024llamafactory}, keeping the vision encoder and SAM2.1-L frozen.
Training begins with imitation of coverage-first trajectories (21K steps from 5.2K training tiles of four public datasets, at most three refinement steps per trajectory; two epochs, learning rate $10^{-4}$, cosine decay, batch size 16).
Later stages (one epoch each at $5\times10^{-5}$, replaying earlier data) add coverage-aware relabelling, proposals of other segmenters, more tissues and wordings, and finally verification on 20K balanced instance questions.

\paragraph{Inference.}
Decoding is greedy; an episode stops at \act{Terminate}, after an unparsable or thrice-repeated action, or after 30 steps (5 when editing another output), and larger images are tiled and stitched.

%% file: sec/4_experiments.tex
\section{Experiments}
\label{sec:exp}

\begin{table*}[t]
\centering\small
\setlength{\tabcolsep}{4pt}
\begin{tabular}{l ccc ccc ccc}
\toprule
\hdr & \multicolumn{3}{c}{MoNuSeg} & \multicolumn{3}{c}{PanNuke} & \multicolumn{3}{c}{PUMA} \\
\cmidrule(lr){2-4}\cmidrule(lr){5-7}\cmidrule(lr){8-10}
\hdr Method & AJI & F1 & PQ & AJI & F1 & PQ & AJI & F1 & PQ \\
\midrule
SAM2 automatic masks~\cite{ravi2024sam2} & .408 & .596 & .440 & .375 & .581 & .440 & .448 & .608 & .486 \\
SAM3~\cite{carion2025sam3} & .000 & .000 & .000 & .000 & .000 & .000 & .011 & .020 & .015 \\
MedSAM3~\cite{liu2025medsam3} & .536 & .671 & .490 & .495 & .612 & .489 & .395 & .488 & .387 \\
PathSegmentor (structured)~\cite{chen2025pathsegmentor} & .414 & .516 & .380 & .331 & .427 & .314 & .305 & .337 & .257 \\
Qwen3-VL-8B agent (prompted) & .020 & .022 & .016 & .009 & .009 & .007 & -- & -- & -- \\
Qwen3-VL-8B boxes + SAM2.1 & .031 & .235 & .171 & .276 & .290 & .269 & .070 & .361 & .294 \\
Single-mask click agent~\cite{ibisagent2026} & .011 & .036 & .034 & .114 & .013 & .043 & .027 & .018 & .019 \\
\ours \methodname (ours) & .555 & .702 & .524 & .562 & .679 & .545 & .618 & .751 & .600 \\
\midrule
\textcolor{gray}{SAM3, noun and threshold searched on labelled images (``cell'')} & \textcolor{gray}{.607} & \textcolor{gray}{.742} & \textcolor{gray}{.563} & \textcolor{gray}{.628} & \textcolor{gray}{.729} & \textcolor{gray}{.598} & \textcolor{gray}{.662} & \textcolor{gray}{.740} & \textcolor{gray}{.598} \\
\ours \methodname{} + SAM3 proposals (ours) & .610 & .755 & .572 & .643 & .753 & .621 & .662 & .754 & .609 \\
\ours \quad + error-typed verification (ours) & \textbf{.613} & \textbf{.764} & \textbf{.580} & \textbf{.646} & \textbf{.762} & \textbf{.631} & \textbf{.669} & \textbf{.770} & \textbf{.625} \\
\bottomrule
\end{tabular}
\caption{\textbf{Segmenting every nucleus.} SAM3 and MedSAM3 receive ``nuclei'' by default. PathSegmentor uses structured prompts. \methodname receives ``Segment all nuclei''. Bottom: SAM3 tuned on training images, then edited in five steps with and without verification (\cref{sec:verify}). F1 is micro-averaged. AJI and PQ are image means after stitching where applicable.}
\label{tab:main}
\end{table*}

\subsection{Datasets and Evaluation Metrics}
\paragraph{Datasets.}
We compare methods on three nucleus instance segmentation benchmarks: MoNuSeg~\cite{kumar2017monuseg} (seven organs, 14 test images of $1000\times1000$ pixels), PanNuke~\cite{gamper2019pannuke} (19 tissue types, 300 test images) and PUMA~\cite{puma2025} (primary and metastatic melanoma, a skin cancer, with 20 test regions of $1024\times1024$ pixels).
Transfer is measured on LyNSeC~\cite{lynsec2024} (lymphoma, a cancer of immune cells, in both the standard H\&E stain, which colours nuclei purple and the rest pink, and immunohistochemistry, an antibody stain that turns selected cells brown), NuInsSeg~\cite{mahbod2024nuinsseg} (31 human and mouse organs) and CryoNuSeg~\cite{mahbod2021cryonuseg} (frozen sections, tissue cut quickly during surgery, with lower image quality; never used for training).
Images are split into non-overlapping tiles of about $256\times256$ pixels ($250\times250$ for MoNuSeg), and predictions are stitched back before scoring. We evaluate the request ``segment all nuclei'' and rewordings never seen in training; training and test images are disjoint by case and region.

\paragraph{Metrics.}
We report the standard nucleus metrics~\cite{graham2019hovernet}: the aggregated Jaccard index (AJI), a pixel overlap over matched instances; object-level F1 under one-to-one matching at IoU 0.5; and panoptic quality (PQ)~\cite{kirillov2019panoptic}, which combines detection and mask quality.

\subsection{Implementation Details}
\paragraph{Baselines.}
Baselines include SAM2 automatic masks, the official SAM3 and MedSAM3 weights with the request noun, PathSegmentor with structured text, an untuned Qwen3-VL-8B agent, Qwen3-VL-8B boxes passed to SAM2.1, and a single-mask agent trained with the official IBISAgent code~\cite{ibisagent2026}, our backbone and our images. PathSegmentor receives ``nuclei-level nuclei in [organ] pathology'', using the available organ metadata when supported and ``multiple'' otherwise. Its instances are 8-connected components of the output mask.

\paragraph{Setup.}
All click-based methods share the frozen SAM2.1-L and the tiles. For SAM3 we also search the noun and threshold that work best on labelled training images (``cell'', 0.4); no test image is used for any choice. From an empty set, \methodname processes a tile in about 11\,s on one RTX 4090.

\subsection{Comparison with State-of-the-Art Methods}

\begin{figure*}[t]
\centering
\includegraphics[width=\linewidth]{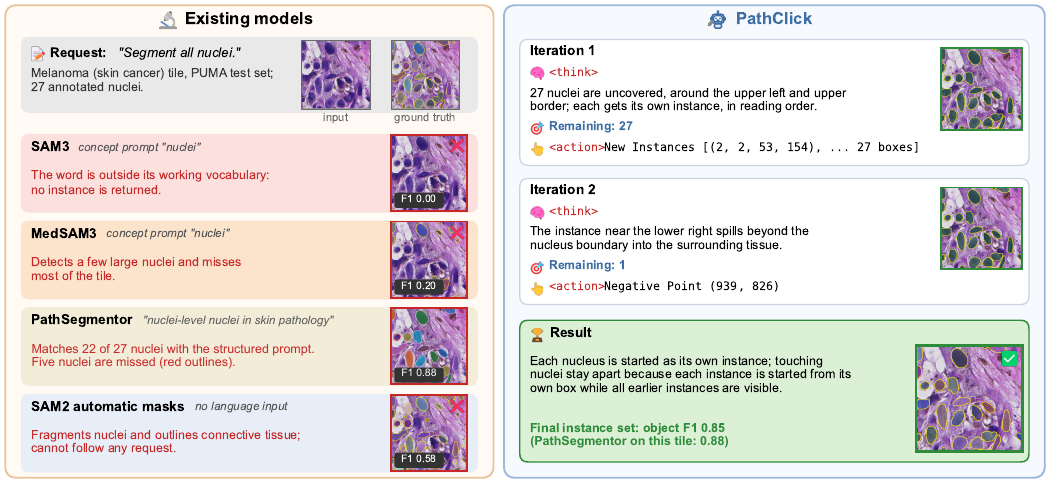}
\caption{\textbf{Segmentation outputs and agent actions} on a second PUMA melanoma tile. With a structured prompt, PathSegmentor matches 22 of 27 nuclei. \methodname adds one box per uncovered nucleus in one action, then trims a mask that leaks into the surrounding tissue.}
\label{fig:qual}
\end{figure*}

\paragraph{Language-driven instance segmentation.}
Under the full-benchmark settings in \cref{tab:main}, standalone \methodname exceeds structured PathSegmentor in object F1 on all three benchmarks, by 0.414 on PUMA.

\paragraph{Why other paradigms fail.}
Given ``nuclei'', SAM3 finds almost nothing and MedSAM3 misses many nuclei on the PUMA tile (\cref{fig:qual}). SAM2 automatic masks ignore the request. The untuned VLM stops after about one action, and the single-mask agent scores near zero on object F1 because it returns one region for many objects.

\paragraph{Improving existing results.}
With a noun searched on labelled images, SAM3 becomes a strong detector, and as the initial instance set it makes \methodname stronger still: within five steps the agent keeps correct instances, adds missed nuclei and removes false ones, lowering F1 on at most 2\% of tiles, and verification adds a further gain on every metric.
Both gains, over SAM3 and of verification over editing alone, are significant under an image-level paired bootstrap, and every MoNuSeg and PUMA test image improves.
A supervised segmenter that takes no request, CellViT~\cite{horst2024cellvit}, remains more accurate on MoNuSeg and PUMA (.823/.840 vs.\ .764/.770), and \methodname leaves its output unchanged.

\subsection{Generalization}
\label{sec:general}

\begin{table}[t]
\centering\small
\setlength{\tabcolsep}{3pt}
\resizebox{\linewidth}{!}{\begin{tabular}{l ccc}
\toprule
\hdr Object F1: alone $\rightarrow$ edited & MoNuSeg & PanNuke & PUMA \\
\midrule
SAM3 (``cell'')~\cite{carion2025sam3} & .742 $\rightarrow$ \textbf{.764} & .729 $\rightarrow$ \textbf{.762} & .740 $\rightarrow$ \textbf{.770} \\
MedSAM3~\cite{liu2025medsam3} & .671 $\rightarrow$ \textbf{.702} & .612 $\rightarrow$ \textbf{.676} & .488 $\rightarrow$ \textbf{.698} \\
SAM2 automatic masks~\cite{ravi2024sam2} & .596 $\rightarrow$ \textbf{.679} & .581 $\rightarrow$ \textbf{.655} & .608 $\rightarrow$ \textbf{.678} \\
\ours \methodname itself & .702 $\rightarrow$ \textbf{.717} & .679 $\rightarrow$ \textbf{.681} & .751 $\rightarrow$ \textbf{.754} \\
\bottomrule
\end{tabular}}
\caption{\textbf{Editing other nucleus segmenters.} The same \methodname verifies and edits (5 steps) each segmenter's instances. Apart from SAM3, whose outputs on training images teach verification, no segmenter's output is seen in training.}
\label{tab:transfer}
\end{table}

\paragraph{Other segmenters.}
One \methodname improves every segmenter on every benchmark (\cref{tab:transfer}), including MedSAM3 and SAM2 automatic masks, whose outputs were never used in training, and the gain grows as the input gets weaker. On glands and on an already accurate supervised segmenter, editing changes little.

\begin{table}[t]
\centering\small
\resizebox{\linewidth}{!}{\begin{tabular}{l ccc}
\toprule
\hdr Object F1 & LyNSeC & NuInsSeg & CryoNuSeg \\
\midrule
SAM2 automatic masks~\cite{ravi2024sam2} & .696 & .332 & .449 \\
MedSAM3~\cite{liu2025medsam3} & .486 & .407 & .384 \\
PathSegmentor (structured)~\cite{chen2025pathsegmentor} & .342 & .075 & .333 \\
\textcolor{gray}{SAM3 (``cell'')~\cite{carion2025sam3}} & \textcolor{gray}{.731} & \textcolor{gray}{.566} & \textcolor{gray}{.621} \\
\midrule
\ours \methodname, zero-shot & .620 & .452 & .423 \\
\ours \methodname & .718 & .501 & .442 \\
\ours \quad + SAM3 proposals, verification & \textbf{.754} & \textbf{.573} & \textbf{.624} \\
\bottomrule
\end{tabular}}
\caption{\textbf{Transfer to new tissues and stains:} lymphoma in H\&E and antibody stains (LyNSeC), 31 organs (NuInsSeg) and frozen sections (CryoNuSeg). Zero-shot: \methodname trained without LyNSeC, NuInsSeg and PUMA. No method is trained on CryoNuSeg. Gray: noun found by searching labelled images.}
\label{tab:gen}
\end{table}

\paragraph{New tissues and stains.}
Even without training on these tissues, \methodname is more accurate than the default concept segmentation baselines (\cref{tab:gen}).
With SAM3 proposals and verification it is the most accurate system on all three, including frozen sections that no method has seen, so checking and editing an instance set does not depend on the tissue or stain of the training data.

\begin{figure*}[t]
\centering
\includegraphics[width=\linewidth]{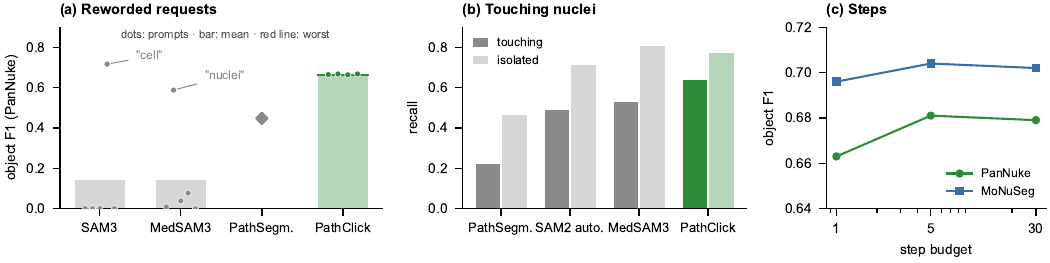}
\caption{\textbf{Analysis.} (a) Object F1 on 60 PanNuke tiles. SAM3 and MedSAM3 receive five nouns, \methodname four unseen sentences, and PathSegmentor its structured prompt (diamond). (b) Recall of the 5.3K test nuclei that touch another nucleus, and of isolated ones. (c) Object F1 under a budget on the number of steps.}
\label{fig:analysis}
\end{figure*}

\begin{table}[t]
\centering\small
\setlength{\tabcolsep}{3pt}
\resizebox{\linewidth}{!}{\begin{tabular}{l ccccc}
\toprule
\hdr Recall & Tumour & Immune & Connective & Dead & Epithelial \\
\midrule
SAM2 automatic masks & .572 & .732 & .554 & .569 & .592 \\
MedSAM3 & .703 & .377 & .591 & .408 & .634 \\
PathSegmentor (structured) & .491 & .209 & .043 & .062 & .475 \\
\ours \methodname & .688 & .652 & .581 & .400 & .671 \\
\textcolor{gray}{SAM3 (``cell'', searched)} & \textcolor{gray}{.870} & \textcolor{gray}{.702} & \textcolor{gray}{.776} & \textcolor{gray}{.662} & \textcolor{gray}{.809} \\
\ours \methodname{} + SAM3 & \textbf{.872} & \textbf{.799} & \textbf{.792} & \textbf{.662} & \textbf{.849} \\
\bottomrule
\end{tabular}}
\caption{\textbf{Cell types.} Recall (IoU 0.5) of the 8.1K PanNuke test nuclei by annotated type: tumour (neoplastic) cells, immune (inflammatory) cells, connective-tissue cells, dead cells, and epithelial cells that line organ surfaces.}
\label{tab:celltype}
\end{table}

\paragraph{Cell types.}
MedSAM3 misses most immune cells, whose nuclei are small and crowded (\cref{tab:celltype}). \methodname finds all five types, and editing SAM3's instances helps most on immune cells.

\begin{figure}[t]
\centering
\includegraphics[width=\linewidth]{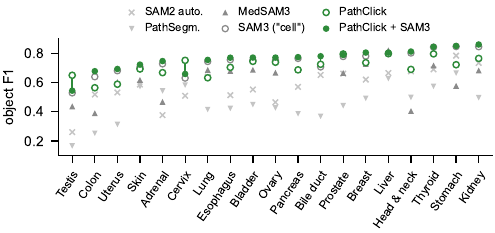}
\caption{\textbf{Organs.} Object F1 on the 19 PanNuke organs (300 test images), sorted by the best \methodname configuration. A vertical line joins it to the best baseline. PathSegmentor uses structured prompts.}
\label{fig:organs}
\end{figure}

\paragraph{Organs and wordings.}
A \methodname configuration is the most accurate on 18 of 19 PanNuke organs (\cref{fig:organs}). SAM3 and MedSAM3 vary across five noun prompts, and \methodname maintains its accuracy across four unseen wordings (\cref{fig:analysis}a).

\subsection{Ablation Studies}

\begin{table}[t]
\centering\small
\resizebox{\linewidth}{!}{\begin{tabular}{l cc cc}
\toprule
\hdr & \multicolumn{2}{c}{Object F1 $\uparrow$} & \multicolumn{2}{c}{MoNuSeg} \\
\cmidrule(lr){2-3}\cmidrule(lr){4-5}
\hdr Training recipe & MoNuSeg & PanNuke & Recall $\uparrow$ & Count err.\ $\downarrow$ \\
\midrule
Prompting only & .022 & .009 & -- & -- \\
Largest-first expert & .072 & .322 & .04 & .92 \\
+ predictable coverage order & .084 & .574 & .07 & .62 \\
+ consistent scale, partial states & \textbf{.712} & .654 & .73 & \textbf{.12} \\
+ coverage-aware improvement & \textbf{.712} & .645 & .75 & .14 \\
\quad \textcolor{gray}{$-$ partial states} & \textcolor{gray}{.642} & \textcolor{gray}{.601} & \textcolor{gray}{.65} & \textcolor{gray}{.16} \\
\ours + instruction diversity, more tissues & .702 & \textbf{.679} & \textbf{.79} & .18 \\
\bottomrule
\end{tabular}}
\caption{\textbf{Training recipe.} Components are added one at a time; gray: the row above without partially covered states. The largest-first expert starts instances on the biggest objects with the segmenter's preferred prompt. Recall at IoU 0.5. Count error is the relative error in the number of predicted instances, $|N_{\text{pred}}-N_{\text{GT}}|/N_{\text{GT}}$.}
\label{tab:recipe}
\end{table}

\paragraph{Coverage-first trajectories.}
\Cref{tab:recipe} adds the components one at a time.
A largest-first expert yields an agent that finds almost no nuclei on dense MoNuSeg tiles and badly misjudges their number, and a predictable order alone mainly helps on PanNuke. The decisive step is a consistent scale together with partially covered states, which turns the failing agent into an accurate one: it learns to keep covering when its first action is incomplete.
Removing only the partial states from the final recipe costs 7 F1 points on MoNuSeg, and the agent then stops covering after its first action and misses a third of the nuclei.

\paragraph{Coverage-aware improvement.}
Relabelling the agent's rollouts raises recall at unchanged MoNuSeg F1, while the count error grows slightly: the agent finds more nuclei but adds a few extra instances, a recall-precision trade-off.

\paragraph{Verification, wordings and tissues.}
Verification raises every metric over editing alone (\cref{tab:main}), so the local view catches errors the full view misses; instruction diversity and more tissues keep accuracy while making the agent robust to unseen wordings (\cref{fig:analysis}a).

\subsection{Further Analysis}
\label{sec:analysis}
\paragraph{Touching nuclei.}
Concept segmenters fail most on nuclei that touch a neighbour, merging them into one region (\cref{fig:analysis}b). \methodname recovers the most touching nuclei, because each box starts its own instance and existing instances stay outlined in the next observation.

\paragraph{Instance sets versus a single mask.}
The single-mask agent finds nuclear tissue (foreground Dice .39--.43) but returns one region (\cref{tab:main}); with the same backbone and images, the gain therefore comes from acting on an instance set.

Later steps, guided by the current result, add missed nuclei and repair masks (\cref{fig:analysis}c).

%% file: sec/5_conclusion.tex
\FloatBarrier
\section{Conclusion}
\label{sec:conclusion}
This paper studied how to segment many densely packed instances, accurately and completely, from a free-form request.
\methodname casts language-driven instance segmentation as the autonomous construction and correction of an instance set, and our experiments confirm that this formulation works for segmentation from scratch, for correcting the results of other segmenters, and across image conditions and request wordings.
Its core idea is that a visual agent can treat its own predictions as feedback, finding what it missed and fixing what it got wrong.
Instance segmentation thus becomes a language-driven process that refines its own result, not a single pixel-level prediction.
We hope this moves visual agents from single objects toward large instance sets and other fine-grained tasks.

%% file: main.bbl
\begin{thebibliography}{60}
\providecommand{\natexlab}[1]{#1}
\providecommand{\url}[1]{\texttt{#1}}
\expandafter\ifx\csname urlstyle\endcsname\relax
  \providecommand{\doi}[1]{doi: #1}\else
  \providecommand{\doi}{doi: \begingroup \urlstyle{rm}\Url}\fi

\bibitem[Bai et~al.(2025)Bai, Cai, Chen, et~al.]{qwen3vl2025}
Shuai Bai, Yuxuan Cai, Ruizhe Chen, et~al.
\newblock Qwen3-vl technical report.
\newblock \emph{arXiv preprint arXiv:2511.21631}, 2025.

\bibitem[Bolya et~al.(2020)Bolya, Foley, Hays, and Hoffman]{bolya2020tide}
Daniel Bolya, Sean Foley, James Hays, and Judy Hoffman.
\newblock {TIDE}: A general toolbox for identifying object detection errors.
\newblock In \emph{European Conference on Computer Vision (ECCV)}, 2020.

\bibitem[Carion et~al.(2026)Carion, Gustafson, Hu, Debnath, et~al.]{carion2025sam3}
Nicolas Carion, Laura Gustafson, Yuan-Ting Hu, Shoubhik Debnath, et~al.
\newblock {SAM} 3: Segment anything with concepts.
\newblock In \emph{ICLR}, 2026.

\bibitem[Chen et~al.(2016)Chen, Qi, Yu, and Heng]{chen2016dcan}
Hao Chen, Xiaojuan Qi, Lequan Yu, and Pheng-Ann Heng.
\newblock {DCAN}: Deep contour-aware networks for accurate gland segmentation.
\newblock In \emph{CVPR}, 2016.

\bibitem[Chen et~al.(2024)Chen, Ding, Lu, Williamson, Jaume, Song, et~al.]{chen2024uni}
Richard~J. Chen, Tong Ding, Ming~Y. Lu, Drew F.~K. Williamson, Guillaume Jaume, Andrew~H. Song, et~al.
\newblock Towards a general-purpose foundation model for computational pathology.
\newblock \emph{Nature Medicine}, 30:\penalty0 850--862, 2024.

\bibitem[Chen et~al.(2026)Chen, Hou, Lin, Wang, et~al.]{chen2025pathsegmentor}
Zhixuan Chen, Junlin Hou, Liqi Lin, Yihui Wang, et~al.
\newblock Segment anything in pathology images with natural language.
\newblock \emph{Nature Computational Science}, 6\penalty0 (9):\penalty0 1024--1038, 2026.

\bibitem[Deng et~al.(2025)Deng, Cui, Liu, Yao, Remedios, Bao, et~al.]{deng2023samwsi}
Ruining Deng, Can Cui, Quan Liu, Tianyuan Yao, Lucas~W. Remedios, Shunxing Bao, et~al.
\newblock Segment anything model ({SAM}) for digital pathology: Assess zero-shot segmentation on whole slide imaging.
\newblock \emph{Electronic Imaging}, 37\penalty0 (14):\penalty0 COIMG--132, 2025.

\bibitem[Elston and Ellis(1991)]{elston1991grading}
Christopher~W. Elston and Ian~O. Ellis.
\newblock Pathological prognostic factors in breast cancer. {I}. {T}he value of histological grade in breast cancer: experience from a large study with long-term follow-up.
\newblock \emph{Histopathology}, 19\penalty0 (5):\penalty0 403--410, 1991.

\bibitem[Gamper et~al.(2019)Gamper, Koohbanani, Benet, Khuram, and Rajpoot]{gamper2019pannuke}
Jevgenij Gamper, Navid~Alemi Koohbanani, Ksenija Benet, Ali Khuram, and Nasir Rajpoot.
\newblock Pannuke: An open pan-cancer histology dataset for nuclei instance segmentation and classification.
\newblock In \emph{European Congress on Digital Pathology}, 2019.

\bibitem[Graham et~al.(2019{\natexlab{a}})Graham, Chen, Gamper, Dou, Heng, Snead, Tsang, and Rajpoot]{graham2019mild}
Simon Graham, Hao Chen, Jevgenij Gamper, Qi Dou, Pheng-Ann Heng, David Snead, Yee~Wah Tsang, and Nasir Rajpoot.
\newblock Mild-net: Minimal information loss dilated network for gland instance segmentation in colon histology images.
\newblock \emph{Medical Image Analysis}, 52:\penalty0 199--211, 2019{\natexlab{a}}.

\bibitem[Graham et~al.(2019{\natexlab{b}})Graham, Vu, Raza, Azam, Tsang, Kwak, and Rajpoot]{graham2019hovernet}
Simon Graham, Quoc~Dang Vu, Shan E~Ahmed Raza, Ayesha Azam, Yee~Wah Tsang, Jin~Tae Kwak, and Nasir Rajpoot.
\newblock Hover-net: Simultaneous segmentation and classification of nuclei in multi-tissue histology images.
\newblock \emph{Medical Image Analysis}, 58:\penalty0 101563, 2019{\natexlab{b}}.

\bibitem[Graham et~al.(2021)Graham, Jahanifar, Azam, Nimir, Tsang, Dodd, Hero, Sahota, Tank, Benes, et~al.]{graham2021lizard}
Simon Graham, Mostafa Jahanifar, Ayesha Azam, Mohammed Nimir, Yee-Wah Tsang, Katherine Dodd, Emily Hero, Harvir Sahota, Atisha Tank, Ksenija Benes, et~al.
\newblock Lizard: A large-scale dataset for colonic nuclear instance segmentation and classification.
\newblock In \emph{ICCV Workshops}, 2021.

\bibitem[Griebel et~al.(2025)Griebel, Archit, and Pape]{griebel2025pathosam}
Titus Griebel, Anwai Archit, and Constantin Pape.
\newblock Segment anything for histopathology.
\newblock In \emph{Medical Imaging with Deep Learning (MIDL), PMLR 301}, 2025.

\bibitem[Gupta and Kembhavi(2023)]{gupta2023visprog}
Tanmay Gupta and Aniruddha Kembhavi.
\newblock Visual programming: Compositional visual reasoning without training.
\newblock In \emph{CVPR}, 2023.

\bibitem[He et~al.(2017)He, Gkioxari, Doll{\'a}r, and Girshick]{he2017maskrcnn}
Kaiming He, Georgia Gkioxari, Piotr Doll{\'a}r, and Ross Girshick.
\newblock Mask {R-CNN}.
\newblock In \emph{ICCV}, 2017.

\bibitem[H{\"o}rst et~al.(2024)H{\"o}rst, Rempe, Heine, Seibold, Keyl, Baldini, Ugurel, Siveke, Gr{\"u}nwald, Egger, and Kleesiek]{horst2024cellvit}
Fabian H{\"o}rst, Moritz Rempe, Lukas Heine, Constantin Seibold, Julius Keyl, Giulia Baldini, Selma Ugurel, Jens Siveke, Barbara Gr{\"u}nwald, Jan Egger, and Jens Kleesiek.
\newblock Cellvit: Vision transformers for precise cell segmentation and classification.
\newblock \emph{Medical Image Analysis}, 94:\penalty0 103143, 2024.

\bibitem[Huang et~al.(2024)Huang, Chen, Mishra, Zheng, Yu, Song, and Zhou]{huang2024cannot}
Jie Huang, Xinyun Chen, Swaroop Mishra, Huaixiu~Steven Zheng, Adams~Wei Yu, Xinying Song, and Denny Zhou.
\newblock Large language models cannot self-correct reasoning yet.
\newblock In \emph{ICLR}, 2024.

\bibitem[Huang et~al.(2023)Huang, Bianchi, Yuksekgonul, Montine, and Zou]{huang2023plip}
Zhi Huang, Federico Bianchi, Mert Yuksekgonul, Thomas~J. Montine, and James Zou.
\newblock A visual--language foundation model for pathology image analysis using medical {Twitter}.
\newblock \emph{Nature Medicine}, 29:\penalty0 2307--2316, 2023.

\bibitem[Ikezogwo et~al.(2023)Ikezogwo, Seyfioglu, Ghezloo, Geva, Mohammed, Anand, Krishna, and Shapiro]{ikezogwo2023quilt}
Wisdom~Oluchi Ikezogwo, Mehmet~Saygin Seyfioglu, Fatemeh Ghezloo, Dylan Stefan~Chan Geva, Fatwir~Sheikh Mohammed, Pavan~Kumar Anand, Ranjay Krishna, and Linda Shapiro.
\newblock Quilt-1{M}: One million image-text pairs for histopathology.
\newblock In \emph{NeurIPS Datasets and Benchmarks}, 2023.

\bibitem[Jiang et~al.(2026)Jiang, Li, Xu, Sun, Ding, Dong, Cai, Zhang, and Yin]{ibisagent2026}
Yankai Jiang, Qiaoru Li, Bin Xu, Hao-Ran Sun, Chao Ding, Jun-Ting Dong, Yu-Xiang Cai, Xuhong Zhang, and Jian-Wei Yin.
\newblock Ibisagent: Reinforcing pixel-level visual reasoning in mllms for universal biomedical object referring and segmentation.
\newblock In \emph{CVPR}, 2026.
\newblock arXiv:2601.03054.

\bibitem[Kirillov et~al.(2019)Kirillov, He, Girshick, Rother, and Doll{\'a}r]{kirillov2019panoptic}
Alexander Kirillov, Kaiming He, Ross Girshick, Carsten Rother, and Piotr Doll{\'a}r.
\newblock Panoptic segmentation.
\newblock In \emph{CVPR}, 2019.

\bibitem[Kirillov et~al.(2023)Kirillov, Mintun, Ravi, Mao, Rolland, Gustafson, Xiao, Whitehead, Berg, Lo, Doll{\'a}r, and Girshick]{kirillov2023sam}
Alexander Kirillov, Eric Mintun, Nikhila Ravi, Hanzi Mao, Chloe Rolland, Laura Gustafson, Tete Xiao, Spencer Whitehead, Alexander~C. Berg, Wan-Yen Lo, Piotr Doll{\'a}r, and Ross Girshick.
\newblock Segment anything.
\newblock In \emph{ICCV}, 2023.

\bibitem[Koohbanani et~al.(2020)Koohbanani, Jahanifar, Tajadin, and Rajpoot]{koohbanani2020nuclick}
Navid~Alemi Koohbanani, Mostafa Jahanifar, Neda~Zamani Tajadin, and Nasir Rajpoot.
\newblock Nuclick: A deep learning framework for interactive segmentation of microscopy images.
\newblock \emph{Medical Image Analysis}, 65:\penalty0 101771, 2020.

\bibitem[Kumar et~al.(2017)Kumar, Verma, Sharma, Bhargava, Vahadane, and Sethi]{kumar2017monuseg}
Neeraj Kumar, Ruchika Verma, Sanuj Sharma, Surabhi Bhargava, Abhishek Vahadane, and Amit Sethi.
\newblock A dataset and a technique for generalized nuclear segmentation for computational pathology.
\newblock \emph{IEEE TMI}, 36\penalty0 (7):\penalty0 1550--1560, 2017.

\bibitem[Lai et~al.(2024)Lai, Tian, Chen, Li, Yuan, Liu, and Jia]{lai2024lisa}
Xin Lai, Zhuotao Tian, Yukang Chen, Yanwei Li, Yuhui Yuan, Shu Liu, and Jiaya Jia.
\newblock Lisa: Reasoning segmentation via large language model.
\newblock In \emph{CVPR}, 2024.

\bibitem[Liu et~al.(2025)Liu, Xue, Cao, Shen, Lu, Li, Chen, and Chen]{liu2025medsam3}
Anglin Liu, Rundong Xue, Xu~R. Cao, Yifan Shen, Yi Lu, Xiang Li, Qianqian Chen, and Jintai Chen.
\newblock {MedSAM3}: Delving into segment anything with medical concepts.
\newblock \emph{arXiv preprint arXiv:2511.19046}, 2025.

\bibitem[Liu et~al.(2023{\natexlab{a}})Liu, Li, Wu, and Lee]{liu2023llava}
Haotian Liu, Chunyuan Li, Qingyang Wu, and Yong~Jae Lee.
\newblock Visual instruction tuning.
\newblock In \emph{NeurIPS}, 2023{\natexlab{a}}.

\bibitem[Liu et~al.(2023{\natexlab{b}})Liu, Xu, Bertasius, and Niethammer]{liu2023simpleclick}
Qin Liu, Zhenlin Xu, Gedas Bertasius, and Marc Niethammer.
\newblock {SimpleClick}: Interactive image segmentation with simple vision transformers.
\newblock In \emph{ICCV}, 2023{\natexlab{b}}.

\bibitem[Liu et~al.(2024)Liu, Zeng, Ren, Li, Zhang, Yang, Li, Yang, Su, Zhu, and Zhang]{liu2024groundingdino}
Shilong Liu, Zhaoyang Zeng, Tianhe Ren, Feng Li, Hao Zhang, Jie Yang, Chunyuan Li, Jianwei Yang, Hang Su, Jun Zhu, and Lei Zhang.
\newblock Grounding {DINO}: Marrying {DINO} with grounded pre-training for open-set object detection.
\newblock In \emph{ECCV}, 2024.

\bibitem[Lu et~al.(2024{\natexlab{a}})Lu, Chen, Williamson, Chen, Liang, Ding, et~al.]{lu2024conch}
Ming~Y. Lu, Bowen Chen, Drew F.~K. Williamson, Richard~J. Chen, Ivy Liang, Tong Ding, et~al.
\newblock A visual-language foundation model for computational pathology.
\newblock \emph{Nature Medicine}, 30:\penalty0 863--874, 2024{\natexlab{a}}.

\bibitem[Lu et~al.(2024{\natexlab{b}})Lu, Chen, Williamson, Chen, Zhao, Chow, et~al.]{lu2024pathchat}
Ming~Y. Lu, Bowen Chen, Drew F.~K. Williamson, Richard~J. Chen, Melissa Zhao, Aaron~K. Chow, et~al.
\newblock A multimodal generative {AI} copilot for human pathology.
\newblock \emph{Nature}, 634:\penalty0 466--473, 2024{\natexlab{b}}.

\bibitem[Ma et~al.(2024)Ma, He, Li, Han, You, and Wang]{ma2024medsam}
Jun Ma, Yuting He, Feifei Li, Lin Han, Chenyu You, and Bo Wang.
\newblock Segment anything in medical images.
\newblock \emph{Nature Communications}, 15:\penalty0 654, 2024.

\bibitem[Madaan et~al.(2023)Madaan, Tandon, Gupta, Hallinan, Gao, Wiegreffe, et~al.]{madaan2023selfrefine}
Aman Madaan, Niket Tandon, Prakhar Gupta, Skyler Hallinan, Luyu Gao, Sarah Wiegreffe, et~al.
\newblock Self-refine: Iterative refinement with self-feedback.
\newblock In \emph{NeurIPS}, 2023.

\bibitem[Mahbod et~al.(2021)]{mahbod2021cryonuseg}
Amirreza Mahbod et~al.
\newblock {CryoNuSeg}: A dataset for nuclei instance segmentation of cryosectioned {H\&E}-stained histological images.
\newblock \emph{Computers in Biology and Medicine}, 132, 2021.

\bibitem[Mahbod et~al.(2024)]{mahbod2024nuinsseg}
Amirreza Mahbod et~al.
\newblock {NuInsSeg}: A fully annotated dataset for nuclei instance segmentation in {H\&E}-stained histological images.
\newblock \emph{Scientific Data}, 11, 2024.

\bibitem[Naji et~al.(2024)Naji, Sancere, Simon, B{\"u}ttner, Eich, Lohneis, and Bozek]{lynsec2024}
Hussein Naji, Lucas Sancere, Adrian Simon, Reinhard B{\"u}ttner, Marie-Lisa Eich, Philipp Lohneis, and Katarzyna Bozek.
\newblock {HoLy-Net}: Segmentation of histological images of diffuse large {B}-cell lymphoma.
\newblock \emph{Computers in Biology and Medicine}, 2024.

\bibitem[Rasheed et~al.(2024)Rasheed, Maaz, Shaji, Shaker, Khan, Cholakkal, Anwer, Xing, Yang, and Khan]{rasheed2024glamm}
Hanoona Rasheed, Muhammad Maaz, Sahal Shaji, Abdelrahman Shaker, Salman Khan, Hisham Cholakkal, Rao~M. Anwer, Eric Xing, Ming-Hsuan Yang, and Fahad~S. Khan.
\newblock {GLaMM}: Pixel grounding large multimodal model.
\newblock In \emph{CVPR}, 2024.

\bibitem[Ravi et~al.(2025)Ravi, Gabeur, Hu, Hu, Ryali, Ma, Khedr, R{\"a}dle, Rolland, Gustafson, et~al.]{ravi2024sam2}
Nikhila Ravi, Valentin Gabeur, Yuan-Ting Hu, Ronghang Hu, Chaitanya Ryali, Tengyu Ma, Haitham Khedr, Roman R{\"a}dle, Chloe Rolland, Laura Gustafson, et~al.
\newblock Sam 2: Segment anything in images and videos.
\newblock In \emph{ICLR}, 2025.

\bibitem[Ren et~al.(2024)Ren, Huang, Wei, Zhao, Fu, Feng, and Jin]{ren2024pixellm}
Zhongwei Ren, Zhicheng Huang, Yunchao Wei, Yao Zhao, Dongmei Fu, Jiashi Feng, and Xiaojie Jin.
\newblock {PixelLM}: Pixel reasoning with large multimodal model.
\newblock In \emph{CVPR}, 2024.

\bibitem[Ronneberger et~al.(2015)Ronneberger, Fischer, and Brox]{ronneberger2015unet}
Olaf Ronneberger, Philipp Fischer, and Thomas Brox.
\newblock U-net: Convolutional networks for biomedical image segmentation.
\newblock In \emph{MICCAI}, 2015.

\bibitem[Ross and Bagnell(2014)]{ross2014aggrevate}
St{\'e}phane Ross and J.~Andrew Bagnell.
\newblock Reinforcement and imitation learning via interactive no-regret learning.
\newblock \emph{arXiv preprint arXiv:1406.5979}, 2014.

\bibitem[Ross et~al.(2011)Ross, Gordon, and Bagnell]{ross2011dagger}
St{\'e}phane Ross, Geoffrey~J. Gordon, and J.~Andrew Bagnell.
\newblock A reduction of imitation learning and structured prediction to no-regret online learning.
\newblock In \emph{AISTATS}, 2011.

\bibitem[Salgado et~al.(2015)Salgado, Denkert, Demaria, Sirtaine, Klauschen, Pruneri, et~al.]{salgado2015tils}
Roberto Salgado, Carsten Denkert, Sandra Demaria, Nicolas Sirtaine, Frederick Klauschen, Giancarlo Pruneri, et~al.
\newblock The evaluation of tumor-infiltrating lymphocytes ({TILs}) in breast cancer: recommendations by an international {TILs} working group 2014.
\newblock \emph{Annals of Oncology}, 26\penalty0 (2):\penalty0 259--271, 2015.

\bibitem[Schick et~al.(2023)Schick, Dwivedi-Yu, Dess{\`\i}, Raileanu, Lomeli, Hambro, Zettlemoyer, Cancedda, and Scialom]{schick2023toolformer}
Timo Schick, Jane Dwivedi-Yu, Roberto Dess{\`\i}, Roberta Raileanu, Maria Lomeli, Eric Hambro, Luke Zettlemoyer, Nicola Cancedda, and Thomas Scialom.
\newblock Toolformer: Language models can teach themselves to use tools.
\newblock In \emph{NeurIPS}, 2023.

\bibitem[Schmidt et~al.(2018)Schmidt, Weigert, Broaddus, and Myers]{schmidt2018stardist}
Uwe Schmidt, Martin Weigert, Coleman Broaddus, and Gene Myers.
\newblock Cell detection with star-convex polygons.
\newblock In \emph{MICCAI}, 2018.

\bibitem[Schuiveling et~al.(2025)Schuiveling, Liu, Eek, Breimer, Suijkerbuijk, Blokx, and Veta]{puma2025}
Mark Schuiveling, Hong Liu, Daniel Eek, Gerben Breimer, Karijn Suijkerbuijk, Willeke Blokx, and Mitko Veta.
\newblock A novel dataset for nuclei and tissue segmentation in melanoma with baseline nuclei segmentation and tissue segmentation benchmarks.
\newblock \emph{GigaScience}, 14:\penalty0 giaf011, 2025.

\bibitem[Shao et~al.(2024)Shao, Wang, Zhu, Xu, Song, et~al.]{shao2024deepseekmath}
Zhihong Shao, Peiyi Wang, Qihao Zhu, Runxin Xu, Junxiao Song, et~al.
\newblock Deepseekmath: Pushing the limits of mathematical reasoning in open language models.
\newblock \emph{arXiv:2402.03300}, 2024.

\bibitem[Sirinukunwattana et~al.(2017)Sirinukunwattana, Pluim, Chen, et~al.]{sirinukunwattana2017glas}
Korsuk Sirinukunwattana, Josien P.~W. Pluim, Hao Chen, et~al.
\newblock Gland segmentation in colon histology images: The glas challenge contest.
\newblock \emph{Medical Image Analysis}, 35:\penalty0 489--502, 2017.

\bibitem[Sofiiuk et~al.(2022)Sofiiuk, Petrov, and Konushin]{sofiiuk2022ritm}
Konstantin Sofiiuk, Ilya~A. Petrov, and Anton Konushin.
\newblock Reviving iterative training with mask guidance for interactive segmentation.
\newblock In \emph{ICIP}, 2022.

\bibitem[Stringer et~al.(2021)Stringer, Wang, Michaelos, and Pachitariu]{stringer2021cellpose}
Carsen Stringer, Tim Wang, Michalis Michaelos, and Marius Pachitariu.
\newblock Cellpose: a generalist algorithm for cellular segmentation.
\newblock \emph{Nature Methods}, 18\penalty0 (1):\penalty0 100--106, 2021.

\bibitem[Sur{\'i}s et~al.(2023)Sur{\'i}s, Menon, and Vondrick]{suris2023vipergpt}
D{\'i}dac Sur{\'i}s, Sachit Menon, and Carl Vondrick.
\newblock {ViperGPT}: Visual inference via python execution for reasoning.
\newblock In \emph{ICCV}, 2023.

\bibitem[Tyen et~al.(2024)Tyen, Mansoor, C{\u{a}}rbune, Chen, and Mak]{tyen2024llms}
Gladys Tyen, Hassan Mansoor, Victor C{\u{a}}rbune, Peter Chen, and Tony Mak.
\newblock {LLMs} cannot find reasoning errors, but can correct them given the error location.
\newblock In \emph{Findings of the Association for Computational Linguistics (ACL)}, 2024.

\bibitem[Wu et~al.(2026)Wu, Liang, Zeng, Xie, and Yu]{wu2026promptgroup}
Yonghuang Wu, Zhenyang Liang, Wenwen Zeng, Xuan Xie, and Jinhua Yu.
\newblock Prompt group-aware training for robust text-guided nuclei segmentation.
\newblock In \emph{MICCAI}, pages 418--427, 2026.

\bibitem[Yang et~al.(2025)Yang, Tan, Wu, Zheng, Peng, Liang, et~al.]{yang2025magma}
Jianwei Yang, Reuben Tan, Qianhui Wu, Ruijie Zheng, Baolin Peng, Yongyuan Liang, et~al.
\newblock Magma: A foundation model for multimodal {AI} agents.
\newblock In \emph{CVPR}, 2025.

\bibitem[Yao et~al.(2023)Yao, Zhao, Yu, Du, Shafran, Narasimhan, and Cao]{yao2023react}
Shunyu Yao, Jeffrey Zhao, Dian Yu, Nan Du, Izhak Shafran, Karthik Narasimhan, and Yuan Cao.
\newblock {ReAct}: Synergizing reasoning and acting in language models.
\newblock In \emph{ICLR}, 2023.

\bibitem[Zelikman et~al.(2022)Zelikman, Wu, Mu, and Goodman]{zelikman2022star}
Eric Zelikman, Yuhuai Wu, Jesse Mu, and Noah Goodman.
\newblock Star: Bootstrapping reasoning with reasoning.
\newblock In \emph{NeurIPS}, 2022.

\bibitem[Zhao et~al.(2025)]{zhao2025biomedparse}
Theodore Zhao et~al.
\newblock A foundation model for joint segmentation, detection and recognition of biomedical objects across nine modalities.
\newblock \emph{Nature Methods}, 2025.

\bibitem[Zheng et~al.(2024)Zheng, Zhang, Zhang, Ye, and Luo]{zheng2024llamafactory}
Yaowei Zheng, Richong Zhang, Junhao Zhang, Yanhan Ye, and Zheyan Luo.
\newblock Llamafactory: Unified efficient fine-tuning of 100+ language models.
\newblock In \emph{ACL (System Demonstrations)}, 2024.

\bibitem[Zhu et~al.(2025)Zhu, Tian, Chen, Zhou, Guo, Liu, Yang, and Shen]{zhu2025segagent}
Muzhi Zhu, Yuzhuo Tian, Hao Chen, Chunluan Zhou, Qingpei Guo, Yang Liu, Ming Yang, and Chunhua Shen.
\newblock Segagent: Exploring pixel understanding capabilities in mllms by imitating human annotator trajectories.
\newblock In \emph{CVPR}, 2025.

\bibitem[Zou et~al.(2023)Zou, Yang, Zhang, Li, Li, Wang, Wang, Gao, and Lee]{zou2023seem}
Xueyan Zou, Jianwei Yang, Hao Zhang, Feng Li, Linjie Li, Jianfeng Wang, Lijuan Wang, Jianfeng Gao, and Yong~Jae Lee.
\newblock Segment everything everywhere all at once.
\newblock In \emph{NeurIPS}, 2023.

\end{thebibliography}
